\documentclass[11pt,letterpaper]{article}
\usepackage[T1]{fontenc}
\usepackage{lmodern}
\usepackage[margin=0.89in]{geometry}
\usepackage{microtype,amsmath,graphicx,booktabs,tabularx,array,xcolor,caption,placeins}
\usepackage[round,authoryear]{natbib}
\usepackage[colorlinks=true,linkcolor=slateink,citecolor=slateink,urlcolor=slateink]{hyperref}

\definecolor{slateink}{HTML}{364A66}
\newcommand{\PhysicsEffect}{0.65}
\newcommand{\PhysicsLow}{0.39}
\newcommand{\PhysicsHigh}{0.91}
\newcommand{\PracticeBase}{13.7}
\newcommand{\PracticeTutor}{36.1}
\newcommand{\ExamBase}{-5.4}
\newcommand{\ExamBaseLow}{-10.0}
\newcommand{\ExamBaseHigh}{-0.9}
\newcommand{\ExamTutor}{-0.4}
\newcommand{\ExamTutorLow}{-3.1}
\newcommand{\ExamTutorHigh}{2.3}
\newcommand{\ScenarioPositive}{50}
\newcommand{\ScenarioZero}{10}
\newcommand{\ScenarioNegative}{4}
\newenvironment{appendixtable}{\par\addvspace{0.8\baselineskip}\noindent\begin{minipage}{\linewidth}\captionsetup{type=table}}{\end{minipage}\par\addvspace{0.8\baselineskip}}
\newcommand{\tabnote}[1]{\par\vspace{4pt}\begin{minipage}{\linewidth}\footnotesize\raggedright #1\end{minipage}}
\newcolumntype{Y}{>{\raggedright\arraybackslash}X}
\newcommand{\doi}[1]{\href{https://doi.org/#1}{doi:\nolinkurl{#1}}}
\hypersetup{
  pdftitle={Beyond the Implant: AI and the Burden of Reaching the Scientific Frontier},
  pdfauthor={Peizhe Zhao},
  pdfsubject={Cognitive augmentation, educational time, and entry into scientific research}
}

\title{\bfseries Beyond the Implant: AI and the Burden of\\
Reaching the Scientific Frontier}
\author{\textbf{Peizhe Zhao}\ensuremath{{}^{\ast}}\\[0.4em]
  \small University College London, London WC1E 6BT, U.K.\\[0.15em]
  \small \ensuremath{{}^{\ast}}Correspondence: \href{mailto:peizhe.zhao.25@ucl.ac.uk}{\nolinkurl{peizhe.zhao.25@ucl.ac.uk}}}
\date{}

\begin{document}
\maketitle
\vspace{-1.1em}

\begin{abstract}
As scientific knowledge accumulates, each new generation may face more to learn before it can contribute. AI offers a form of external cognitive support that could change how learners acquire and use that knowledge. We propose that structured AI tutoring could shorten the time to a durable competency standard and advance research entry where access permits. We tested observable implications using two U.S. doctorate data releases, public records from two educational experiments, and a deterministic model of research entry and exit. The U.S. median time from bachelor's degree to doctorate rose from 8.7 years in 1975 to 10.9 in 1995 and fell to 8.6 in 2025. A segmented model reduced leave-one-cohort-out error from 0.96 to 0.38 years in that series. In an undergraduate physics crossover, the AI condition had a higher immediate post-test score in 122 pairs (\PhysicsEffect\ points out of 6, 95\% CI \PhysicsLow\ to \PhysicsHigh), while the pre-to-post gain difference was less precise. Across 44 high-school mathematics classrooms, standard and guarded GPT access raised assisted practice scores by \PracticeBase\ and \PracticeTutor\ percentage points relative to control, respectively. Both practice effects were larger than the corresponding unaided exam effects. A four-year advance in readiness changed modeled research spans by \(-1\) to \(+5\) years across 64 scenarios. The findings identify where faster learning could translate into more time for research. Measuring that translation requires a shared delayed mastery threshold and linked records of placements and research activity.
\end{abstract}


\section{Introduction}

Every scientific advance leaves later researchers more knowledge to draw on and potentially more to learn before they can contribute. \citet{jones2009} formalized this tension as the burden of knowledge. As the stock of useful methods and findings grows, researchers can spend longer in preparation, specialize more narrowly, or rely more heavily on collaborators. These responses give teams access to broader expertise, while the time an individual can devote to training and research remains finite. The question is whether the means of acquiring and accessing knowledge can change fast enough to relieve that pressure.

Imagine being able to call up the right scientific method as readily as recalling something already learned. An implanted memory aid is one way to picture that capability. Human memory-prosthesis experiments have examined specific tasks such as visual recognition \citep{hampson2018}. AI makes a related capability available through an external tool. A learner who encounters an unfamiliar method can ask for an explanation, trace it to a source, and get feedback on an attempted application. The analogy concerns the time between needing knowledge and putting it to use. An AI system designed around reliable sources, deliberate practice, and independent checks might turn some of that immediate assistance into lasting competence \citep{clark1998,kestin2025}.

The distinction matters at each step from education to scientific work. Faster task completion measures performance under the conditions in which the tool is used. Durable competence requires the learner to retain a method and apply it independently to a new problem. Earlier competence can advance research participation when placements and supervision are available. An earlier start can in turn add active research time, depending on interruptions and when participation ends. Studies of academic acceleration provide a precedent for examining earlier educational transitions and first publications \citep{park2013}. Studies of AI-supported learning distinguish assisted performance from independent outcomes and raise questions about which educational designs can make gains last \citep{kovari2026,blumen2026,chen2026,chan2026}.

We propose the \emph{AI-Mediated Educational Compression Hypothesis} (AI-ECH), which links earlier attainment of a fixed, durable competency standard to earlier supervised research participation and potentially more active research time. We characterize historical changes in doctorate completion time, reanalyse two experiments on AI-supported learning, and model how entry requirements and exit can alter the gains. Faster practice with unchanged time to confirmed mastery, or earlier mastery with unchanged placement in a flexible system, would weaken the corresponding link.

\section{Conceptual framework}

\subsection{Knowledge accumulation and the timing of entry}

The knowledge burden concerns the time required to become capable of contributing, whereas available historical indicators typically register events after some of that learning has already occurred. \citet{jones2010} documents later major achievements in selected twentieth-century cohorts. \citet{jonesweinberg2011} finds variation over time in the age at Nobel-recognized work and links some of it to disciplinary changes in training and the nature of the work. Patents and prize-winning achievements capture selected contributions. Team authorship has also grown, and research productivity has fallen in several economic settings \citep{wuchty2007,bloom2020}. These trends motivate the burden hypothesis, while leaving an individual's required preparation time unidentified.

\subsection{From practice to independent competence}

AI tutoring can organize prerequisites, offer worked examples, diagnose misconceptions, and adapt practice. Individualized tutoring and research on cognitive load motivate the possibility that reducing unproductive search can help learners acquire a schema \citep{bloom1984,sweller1988}. External cognitive support can make specialized information available when needed \citep{clark1998}. In this sense, AI can serve as a noninvasive form of cognitive augmentation. It may extend the work a learner can perform by making explanations, methods, and feedback accessible in the course of a task. A lasting educational gain depends on whether the learner subsequently retains the relevant method, transfers it to a new problem, and detects errors independently.

\begin{figure}[!htb]
\centering
\includegraphics[width=\linewidth]{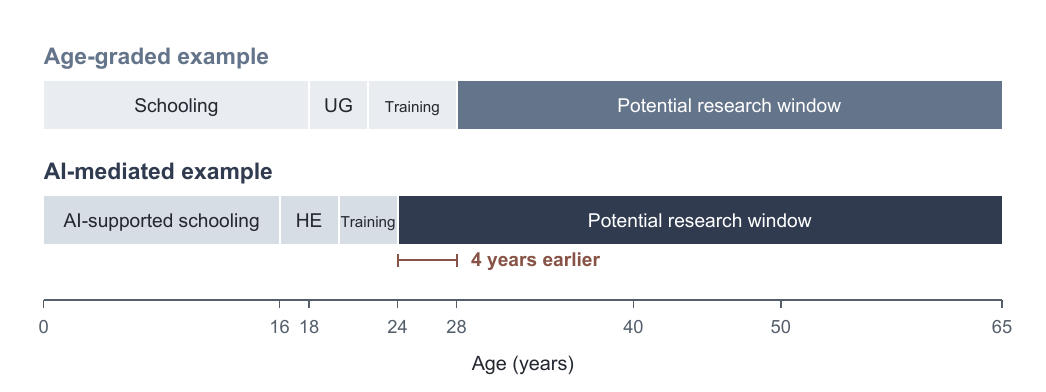}
\caption{Illustrative timing of two educational pathways. UG denotes undergraduate study and HE denotes higher education. The age-graded and AI-mediated examples enter higher education at 18 and 16 and enter research at 28 and 24, respectively. With a shared endpoint at 65, the example with earlier entry has four additional calendar years available for research.}
\label{fig:pathways}
\end{figure}

\begin{figure}[!htb]
\centering
\includegraphics[width=\linewidth]{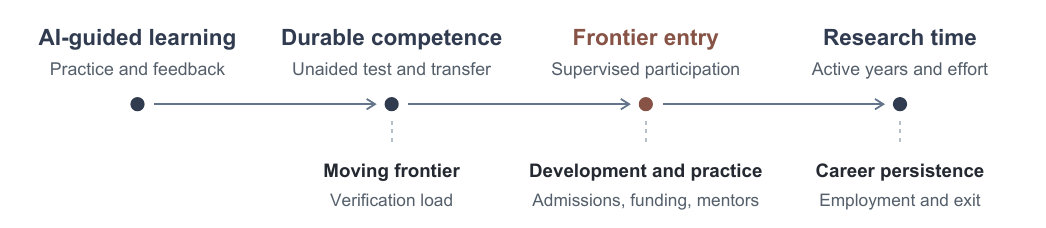}
\caption{Hypothesized transitions from instruction to research participation. Arrows trace the proposed sequence from AI-guided learning to durable competence, entry into research, and research time. Dotted leaders associate each downstream outcome with conditions that can limit it.}
\label{fig:mechanism}
\end{figure}

Figure~\ref{fig:pathways} illustrates how the timing of learning, training, and research could differ across two pathways. The ages are illustrative. Figure~\ref{fig:mechanism} sets out the three transitions that must be observed separately. A field could define durable competence by delayed unaided assessment of core methods and transfer to unseen problems. A qualifying research contribution could then be assessed through a supervised task that the learner can defend, reproduce, and check for errors. Admission, project placement, degree completion, first qualifying contribution, and first independent contribution are distinct events.

\subsection{Entry thresholds and time available for research}

For pathway \(j\), let \(K_j\) denote the age at durable knowledge readiness, \(D_j\) developmental readiness, \(P_j\) practical readiness, and \(I_j\) the age at the first admissible opportunity. Write \(R_j\) for the age at sustained exit from research. The model requires all four entry conditions and defines the potential calendar span \(S_j\) by
\begin{align}
F_j &= \max(K_j,D_j,P_j,I_j),\\
S_j &= \max(0,R_j-F_j).
\end{align}
When both pathways have positive spans, the change in potential calendar time decomposes as
\begin{equation}
S_{\mathrm{AI}}-S_0=(F_0-F_{\mathrm{AI}})+(R_{\mathrm{AI}}-R_0).
\end{equation}
Earlier mastery changes entry only when the latest other threshold permits it. The effect on calendar span also depends on exit. If \(q_j(a)\in[0,1]\) is the fraction of a full-time year spent on research at age \(a\), an extension allows for part-time work and interruptions:
\begin{equation}
S_j^{\mathrm{active}}=\int_{F_j}^{\max(F_j,R_j)} q_j(a)\,da.
\end{equation}
Active research time and the quantity or quality of its outputs are separate outcomes. Table~\ref{tab:hypotheses} specifies observations that could test or weaken the links.

\begin{table}[!htb]
\centering
\small
\caption{Testable propositions for educational compression and research entry.}
\label{tab:hypotheses}
\begin{tabularx}{\linewidth}{@{}p{0.06\linewidth}YYY@{}}
\toprule
 & Proposition & Observable outcome & Evidence against the proposition\\
\midrule
H1 & Greater prerequisite burden lengthens preparation & Field-level preparation requirements and stable entry milestones & Entry times stay flat or decline as measured requirements rise\\
H2 & Structured AI advances durable readiness & Time to confirmed unaided mastery and transfer & Faster practice with unchanged or later mastery\\
H3 & Earlier readiness advances entry under flexible access & Dates of eligibility, placement, and verified contribution & Earlier eligibility with unchanged placement timing\\
H4 & Earlier entry increases active research time & Research intensity, interruptions, re-entry, and exit & Earlier exit or lower intensity absorbs the gain\\
H5 & Reallocated time offsets some knowledge burden & Entry standards and the share of time spent in research & A faster-moving frontier or displaced entry absorbs gains\\
H6 & Practical and developmental requirements constrain gains & Separate assessments of practice, collaboration, ethics, and verification & Equivalent outcomes across those domains after less exposure\\
\bottomrule
\end{tabularx}
\end{table}

\section{Methods}

\subsection{Study design and evidentiary scope}

We combined a historical analysis of U.S. doctorate cohorts, secondary analyses of two educational experiments with public participant-level records, and a deterministic evaluation of the entry--exit model. The historical analysis examined whether doctorate completion times changed monotonically. The experimental analyses examined immediate scores after two teaching formats and the distinction between performance with access to AI and performance after access was withdrawn. The model evaluated which combinations of readiness, opportunity and exit would carry an educational advance into a longer research span. The three components concern different populations and outcomes and were not pooled. The analyses were specified for this retrospective reanalysis.

A single reviewer also conducted a targeted narrative search through 1 December 2026 using scholarly and general searches, publisher and working-paper records, backward citation chaining and official statistics. We retained primary sources measuring instructional time, unaided assessment, retention, transfer, educational transitions or career timing and recorded the comparison group, outcome timing and report version. This search supplied context for the framework and located studies with evidence against individual links.

\subsection{Historical doctorate cohorts}

We extracted the medians in Tables 1--12 and 3--7 of the 2024 and 2025 U.S. Survey of Earned Doctorates (SED) releases \citep{sed2024,sed2025}. Table 1--12 reports 11 five-year-spaced award cohorts per release. It measures elapsed time from bachelor's degree, graduate-school entry, and doctoral-program entry, with doctoral-program data available for the final three cohorts. Table 3--7 reports age at award and age-bin shares among recipients reporting birth year. We retained the published field groupings, timing definitions and suppression codes. We used complete published cells as reported, without weighting, interpolating or imputing missing cells. The 2025 edition documents partial coverage at 17 institutions, and the trend series uses a harmonized taxonomy following a 2021 classification change.

For the bachelor and graduate clocks, we fit two descriptive functions to each of three overlapping aggregates (all fields, science and engineering, and fields outside science and engineering). With \(t\) measured in decades from 1995 and \(y_t\) the cohort median in years, the segmented model was
\begin{equation}
\widehat y_t=\beta_0+\beta_1t+\beta_2(t-\kappa)_{+},
\qquad (x)_{+}=\max(0,x).
\end{equation}
The affine comparison set \(\beta_2=0\). We selected \(\kappa\) by minimizing squared error over observed years with at least three cohorts strictly on each side, choosing the earliest knot in the event of a tie. For leave-one-cohort-out validation, we refitted both models and reselected the hinge in every training fold. We also fit each model on one release and evaluated it on the ten staggered cohorts of the other release whose years were inside the training range. We compared root-mean-square errors (RMSEs) in years. The same survey generated both series, so agreement tests the choice of calendar grid. The observations are published cohort medians, the aggregates overlap, and the model is evaluated as a description of curve shape. The three doctoral-clock points are summarized without fitting a trend.

\subsection{Undergraduate physics crossover}

The physics study assigned small peer groups to a teaching sequence covering two topics in consecutive weeks \citep{kestin2025}. The AI condition combined a purpose-built tutor with an out-of-class lesson. The comparator was in-class active learning. The archived file contains 316 scored lessons from 194 learners: 122 with both conditions, 52 with only a classroom record and 20 with only an AI record. Peer-group, period, topic and test-version identifiers were unavailable in the public file. The archive did not identify which condition a learner with a single recorded lesson experienced first.

The primary contrast was the mean within-learner post-test difference among the 122 complete pairs, with both tests on a six-point scale. We also evaluated within-learner pre-to-post gains, two exploratory post-test cutoffs (4 and 5 points), and a pre-test diagnostic. Let \(d_i=h(Y_{i,\mathrm{AI}})-h(Y_{i,\mathrm{class}})\), where \(h\) returns the score or a binary indicator for attaining a cutoff. We estimated \(\widehat\Delta=\overline d\), with the pointwise 95\% interval \(\overline d\pm t_{0.975,n-1}s_d/\sqrt{n}\). For cutoff results we multiplied the contrast by 100 to report percentage points. Two-sided paired \(t\) tests compare each mean difference with zero. We adjusted their \(P\) values by Holm's procedure across the four post-test, gain and cutoff comparisons. The pre-test diagnostic fell outside this family. We report an exact binomial sign test on the nontied pairs and \(d_z=\overline d/s_d\) for scores as descriptive robustness checks.

We tested sensitivity to baseline adjustment by regressing the paired post-test difference on the paired pre-test difference and reporting the intercept, with HC3 standard errors. We also fit two lesson-level models using the full archive, before and after adjusting for pre-test score, with learner-clustered standard errors. These secondary tests use independence across learners as a working assumption and cannot account for the original peer-group assignment, sequence, carryover or selective availability of both lessons. We treated the results as observed contrasts. Time summaries used available records in each condition. The measured AI minutes register platform use. The classroom minutes are the scheduled teaching block net of testing, coded as 60 minutes for each observed record. We tabulated AI records that met a score cutoff within this logged exposure and used the 60-minute allotment as a descriptive benchmark.

\subsection{High-school mathematics study}

We downloaded the authors' public session-score file and analysis script at a fixed repository commit \citep{bastani2025}. In the original study, the school randomly allocated students to non-honors classrooms. The researchers assigned classrooms to control, standard GPT-4 access (GPT Base), or teacher-designed guarded access (GPT Tutor) using a constrained allocation based on observed characteristics and scheduling. The control could use books and notes for practice. The second phase of each session comprised an unaided exam. Treatment remained fixed for each classroom across up to four sessions. We analyzed the two outcomes in separate regressions. The published sample rule excluded honors classrooms. We kept all non-honors rows for descriptives and used complete covariate records for the primary regressions. Scores were observed in all archived rows.

For student \(i\), classroom \(j\) and session \(s\), let \(Y_{ijs}\) be the percentage of available points. We reproduced the publisher's adjusted specification with assigned treatment, prior grade-point average, and fixed effects for teacher, session, grader and grade year:
\begin{equation}
Y_{ijs}=\alpha+\theta_B B_j+\theta_T T_j+
         \rho\,\mathrm{GPA}_{i}+\sum_k \eta_k Z_{k,ijs}+\varepsilon_{ijs}.
\end{equation}
Here \(B_j\) and \(T_j\) indicate assignment to GPT Base and GPT Tutor. We estimated both contrasts with control plus the direct contrast \(\theta_T-\theta_B\). The observation is a student-session and the covariance clusters at the classroom level, accounting for repeated sessions within the same pupils and shared classroom conditions. The finite-sample CR1 multiplier was \(\{G/(G-1)\}\{(N-1)/(N-r)\}\), where \(G\) is the number of classrooms, \(N\) is the number of observations and \(r\) is the rank of the design matrix. Pointwise intervals and two-sided tests used a \(t_{G-1}\) reference distribution. We applied Holm adjustment across the six arm contrasts (three per phase). This approximate inference conditions on the observed design and covariates. In a separate exploratory family, we fit the same specification to the within-session difference between assisted and unaided scores. This contrast estimates the difference between arm coefficients across phases and preserves their within-class covariance. We adjusted its three \(P\) values by Holm's procedure. The phases used different assessments, so this comparison is on the percentage-of-available-points scale.

We compared the adjusted results with models adjusting only for grade and session, first including all non-honors observations and then restricting to the same records as the primary models. This separates covariate adjustment from record exclusion. We then added honors classrooms to the adjusted specification and assessed influence by refitting the primary model after omitting each classroom in turn. The inclusion of honors classrooms changes the composition of the sample and the original student allocation rule. The leave-one-classroom-out range measures coefficient sensitivity to deletion of one classroom.

\subsection{Validation of the entry--exit model}

Let \(L\) be the latest of the three entry thresholds apart from knowledge readiness in the AI pathway, \(c\) the assumed readiness advance before offsets, \(b\) an offset for verification or moving prerequisites, and \(\delta_R=R_{\mathrm{AI}}-R_0\). Setting \(F_0=K_0=31\) and \(R_0=65\), the formula for positive spans becomes
\begin{equation}
\label{eq:sensitivity}
\Delta S=\min(c-b,31-L)+\delta_R.
\end{equation}
A positive gain requires both \(c-b> -\delta_R\) and \(31-L>-\delta_R\). When these conditions can be met, the gain rises one-for-one with additional readiness advance until it reaches \(31-L+\delta_R\). The four illustrative cases in Fig.~\ref{fig:scenario} vary \(c\) from 0 to 8 years, successively adding an entry floor at age 27, a two-year readiness offset and a one-year earlier exit.

We additionally enumerated 576 combinations of \(c\in\{0,\dots,8\}\), \(L\in\{23,25,27,29\}\) years of age, \(b\in\{0,1,2,3\}\) years and \(\delta_R\in\{-2,-1,0,1\}\) years. For each combination we computed the span from entry and exit ages and verified equality with Eq.~\ref{eq:sensitivity}. The group of 64 cases for a given \(c\) is a sensitivity grid with no fitted parameter distribution. The 36 evaluations in the four illustrative cases were verified separately.

\subsection{Implementation}

Analyses ran in Python 3.12 with NumPy 2.3.5, pandas 2.2.3 and SciPy 1.15.3. Models used least squares with the estimability of reported clustered contrasts checked against the design matrix. Timing summaries use linearly interpolated quartiles. The analysis scripts regenerate numerical tables and machine-readable results from the archived inputs.

\section{Results}

\subsection{Doctorate completion times rose and then fell}

\begin{figure}[!htb]
\centering
\includegraphics[width=\linewidth]{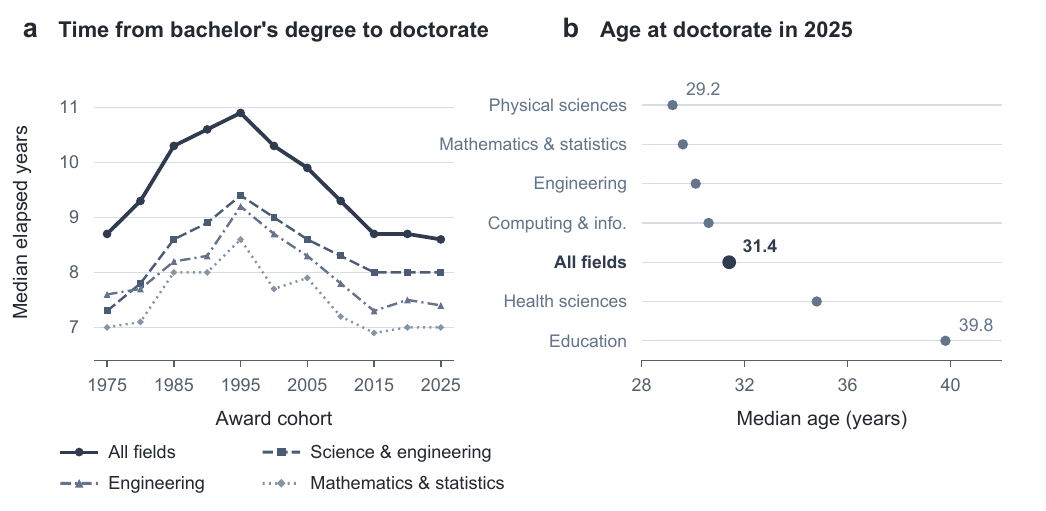}
\caption{Published medians for U.S. research doctorate recipients. \textbf{a}, Time from bachelor's degree to doctorate for 11 award cohorts at five-year intervals. Science and engineering includes engineering and mathematics and statistics. Lines connect published cohort medians. \textbf{b}, Median age at award for selected fields and all fields among 54,277 recipients reporting a birth year in 2025. Sources are SED Tables 1--12 and 3--7 \citep{sed2025}.}
\label{fig:doctorate}
\end{figure}

Across all fields, the median elapsed time from bachelor's degree to doctorate rose from 8.7 years in 1975 to an observed peak of 10.9 in 1995 and fell to 8.6 in 2025 (Fig.~\ref{fig:doctorate} and Table~\ref{tab:sed-contrasts}). Science and engineering followed the same shape at lower levels, with medians of 7.3, 9.4 and 8.0 years. Outside science and engineering, the corresponding medians were 11.0, 15.7 and 12.7 years. The decline from the 1995 observation was larger outside science and engineering (3.0 vs 1.4 years). Since 2015, the bachelor's clock changed by \(-0.1\) years overall, 0.0 years in science and engineering and \(+0.5\) years outside it. The more recent doctoral-program clock changed from 5.7 to 5.8 years overall, with no change in science and engineering. Table~\ref{tab:sed-fields} gives the latest medians and decade changes by field and clock for both releases.

The segmented function reduced held-out error for all 12 clock-by-aggregate-by-release combinations in both validation exercises (Table~\ref{tab:sed-validation}). For the all-field 2025 bachelor's clock, the selected knot was 1990. The fitted slope changed from \(+1.50\) to \(-0.73\) years per decade. The leave-one-cohort-out RMSE fell from 0.96 to 0.38 years, and the staggered-grid error fell from 0.66 to 0.19. Refitting on the earlier release selected a 1994 knot and gave slopes of \(+1.08\) and \(-0.87\) years per decade. Across the 12 comparisons, knots fell between 1989 and 1995. Their spread reflects the limited calendar resolution of these series.

The 2025 median age at award was 31.4 among 54,277 recipients reporting birth year, the same median as for 54,344 recipients in 2024 (Table~\ref{tab:sed-ages}). In 2025, the median was 29.2 in physical sciences and 39.8 in education. The share older than 45 was 0.9\% in physical sciences and 28.0\% in education. Differences in recipients' ages and time since the bachelor's degree can reflect employment, interruptions and program structures in addition to academic preparation. These two editions cover doctorate completers.

% Begin tables/blocks-sed.tex
\begin{table}[!htbp]
\centering\small
\caption{Elapsed time to U.S. research doctorate by field group and timing origin.}
\label{tab:sed-contrasts}
\begin{tabular*}{\linewidth}{@{\extracolsep{\fill}}llrrlrrrr@{}}
\toprule
Field & Origin & First year & First & Peak year(s) & Peak & 2025 & $\Delta$30 yr & $\Delta$10 yr \\
\midrule
% Begin tables/sed-contrasts.tex
% Generated by research/statistical_analysis.py
All fields & Bachelor's & 1975 & 8.7 & 1995 & 10.9 & 8.6 & -2.3 & -0.1 \\
All fields & Graduate & 1975 & 7.5 & 1985, 1990, 1995 & 8.7 & 7.0 & -1.7 & -0.3 \\
All fields & Doctoral & 2015 & 5.7 & 2020, 2025 & 5.8 & 5.8 & --- & 0.1 \\
S\&E & Bachelor's & 1975 & 7.3 & 1995 & 9.4 & 8.0 & -1.4 & 0.0 \\
S\&E & Graduate & 1975 & 6.4 & 1995 & 7.7 & 6.8 & -0.9 & 0.0 \\
S\&E & Doctoral & 2015 & 5.7 & 2015, 2025 & 5.7 & 5.7 & --- & 0.0 \\
Non-S\&E & Bachelor's & 1975 & 11.0 & 1995 & 15.7 & 12.7 & -3.0 & 0.5 \\
Non-S\&E & Graduate & 1975 & 9.2 & 1990 & 12.7 & 10.0 & -2.2 & 0.1 \\
Non-S\&E & Doctoral & 2015 & 6.3 & 2015 & 6.3 & 5.9 & --- & -0.4 \\
% End tables/sed-contrasts.tex
\bottomrule
\end{tabular*}
\tabnote{Times are published award-cohort medians, in years. Changes subtract the median in 1995 or 2015 from the median in 2025. The doctoral-program origin has observations for 2015, 2020 and 2025. The three field groups overlap. S\&E, science and engineering. Source: SED Table 1--12 \citep{sed2025}.}
\end{table}

\begin{table}[!htbp]
\centering\small
\caption{Fitted slopes and held-out prediction errors for U.S. doctorate time series.}
\label{tab:sed-validation}
\begin{tabular*}{\linewidth}{@{\extracolsep{\fill}}lllrrrrr@{}}
\toprule
Release & Field & Origin & Knot &
\shortstack{Pre-knot\\slope} & \shortstack{Post-knot\\slope} &
\shortstack{Leave-one-out\\RMSE} & \shortstack{Staggered-grid\\RMSE} \\
\midrule
% Begin tables/sed-validation.tex
% Generated by research/statistical_analysis.py
2024 & All fields & Bachelor's degree & 1,994 & 1.08 & -0.87 & 0.98 / 0.32 & 0.77 / 0.19 \\
2024 & All fields & Graduate school & 1,989 & 0.96 & -0.47 & 0.62 / 0.30 & 0.53 / 0.20 \\
2024 & S\&E & Bachelor's degree & 1,994 & 0.98 & -0.50 & 0.73 / 0.25 & 0.60 / 0.14 \\
2024 & S\&E & Graduate school & 1,994 & 0.52 & -0.28 & 0.41 / 0.20 & 0.40 / 0.15 \\
2024 & Non-S\&E & Bachelor's degree & 1,989 & 3.42 & -1.05 & 1.91 / 0.84 & 1.48 / 0.37 \\
2024 & Non-S\&E & Graduate school & 1,989 & 2.45 & -0.85 & 1.41 / 0.64 & 1.04 / 0.28 \\
2025 & All fields & Bachelor's degree & 1,990 & 1.50 & -0.73 & 0.96 / 0.38 & 0.66 / 0.19 \\
2025 & All fields & Graduate school & 1,990 & 0.98 & -0.54 & 0.67 / 0.27 & 0.38 / 0.19 \\
2025 & S\&E & Bachelor's degree & 1,995 & 0.94 & -0.52 & 0.74 / 0.28 & 0.52 / 0.18 \\
2025 & S\&E & Graduate school & 1,990 & 0.86 & -0.25 & 0.48 / 0.18 & 0.29 / 0.17 \\
2025 & Non-S\&E & Bachelor's degree & 1,990 & 3.17 & -1.04 & 1.79 / 0.75 & 1.38 / 0.49 \\
2025 & Non-S\&E & Graduate school & 1,990 & 2.12 & -0.83 & 1.29 / 0.71 & 1.00 / 0.40 \\
% End tables/sed-validation.tex
\bottomrule
\end{tabular*}
\tabnote{Slope units are years per decade. Each error cell reports linear / one-hinge RMSE, in years. Each release contributes 11 cohorts to within-series validation and 10 overlapping years from the other release to staggered-grid validation. Knots were selected independently within each training set. S\&E, science and engineering. Sources: SED Table 1--12 \citep{sed2024,sed2025}.}
\end{table}
% End tables/blocks-sed.tex
\FloatBarrier

\subsection{Physics post-test differences exceeded pre-to-post gain differences}

Across the 316 archived lessons, median immediate post-test scores were 4.5 with AI and 3.5 in class (Table~\ref{tab:physics-summary}). Among the 122 students observed in both conditions, the mean post-test difference was \PhysicsEffect\ points out of 6 (95\% CI \PhysicsLow\ to \PhysicsHigh, paired \(d_z=0.45\)). Scores were higher after AI in 78 pairs, equal in 10 and higher after class in 34 (Table~\ref{tab:physics-effects}). At least four points were more common after AI by 31.15 percentage points. The difference at the five-point cutoff was 17.21 percentage points.

The mean paired pre-test difference was 0.25 points (95\% CI \(-0.12\) to 0.61). The mean within-lesson gain difference was 0.40 points (95\% CI \(-0.01\) to 0.81, adjusted \(P=0.054\)). A model of the post-test difference that included the pre-test difference estimated 0.62 points (95\% CI 0.36 to 0.87). Including learners with a single recorded lesson gave an adjusted difference of 0.70 points (95\% CI 0.46 to 0.94) in the learner-clustered model (Table~\ref{tab:physics-robust}). These estimates show how the choice of endpoint and the available baseline information changed the comparison.

Median AI platform time was 49.3 minutes (IQR 39.2--62.0) in the 141 sessions with timing. Of these, 100 sessions (70.9\%) logged less than the 60-minute classroom reference, 78 (55.3\%) also reached at least four post-test points and 40 (28.4\%) also reached at least five. The corresponding time distribution in class was fixed by design in the archive. The joint counts describe immediate scores observed during recorded AI exposure. The study did not repeatedly assess when learners first reached and retained a common standard.

% Begin tables/blocks-physics.tex
\begin{table}[!htbp]
\centering\small
\caption{Scores and timing in the archived undergraduate physics lessons.}
\label{tab:physics-summary}
\begin{tabular*}{\linewidth}{@{\extracolsep{\fill}}lrrrr@{}}
\toprule
 & \multicolumn{2}{c}{Active classroom (174)} & \multicolumn{2}{c}{AI tutor (142)} \\
\cmidrule(lr){2-3}\cmidrule(l){4-5}
Outcome & Mean (SD) & Median [Q1, Q3] & Mean (SD) & Median [Q1, Q3] \\
\midrule
% Begin tables/physics-description.tex
% Generated by research/statistical_analysis.py
Pre-test score & 2.56 (1.28) & 2.50 [1.54, 3.50] & 2.80 (1.37) & 3.00 [2.00, 4.00] \\
Post-test score & 3.57 (1.30) & 3.50 [2.87, 4.50] & 4.31 (1.01) & 4.50 [4.00, 5.00] \\
Within-lesson gain & 1.01 (1.62) & 1.21 [0.00, 2.12] & 1.51 (1.52) & 1.58 [0.50, 2.50] \\
Score $\geq 4$ & 76/174 (43.7\%) & --- & 110/142 (77.5\%) & --- \\
Score $\geq 5$ & 34/174 (19.5\%) & --- & 52/142 (36.6\%) & --- \\
Recorded minutes & 60.00 (0.00) & 60.00 [60.00, 60.00] & 52.49 (26.95) & 49.28 [39.20, 61.97] \\
% End tables/physics-description.tex
\bottomrule
\end{tabular*}
\tabnote{Parentheses in column headers show lesson counts. Scores are available for all 316 lessons from 194 learners. Cutoff rows give count/lessons (percentage). Timing is available for 171 classroom and 141 AI records. The classroom block was a fixed 60-minute allotment, and AI minutes record platform use. Q1 and Q3 are the 25th and 75th percentiles. Data: \citet{kestin2025}.}
\end{table}

\begin{table}[!htbp]
\centering\small
\caption{Within-learner contrasts in the undergraduate physics archive.}
\label{tab:physics-effects}
\begin{tabular*}{\linewidth}{@{\extracolsep{\fill}}lrrrrrrr@{}}
\toprule
Outcome & AI $-$ class & 95\% CI & $t$ & df & $P$ & Holm $P$ & \shortstack{AI/tie/class\\counts} \\
\midrule
% Begin tables/physics-effects.tex
% Generated by research/statistical_analysis.py
Post-test score (points) & 0.65 & [0.39, 0.91] & 4.94 & 121 & $2.53\times10^{-6}$ & $7.59\times10^{-6}$ & 78/10/34 \\
Pre-to-post gain (points) & 0.40 & [-0.01, 0.81] & 1.95 & 121 & 0.054 & 0.054 & 63/6/53 \\
Score $\geq 4$ (pp) & 31.15 & [20.32, 41.98] & 5.69 & 121 & $8.83\times10^{-8}$ & $3.53\times10^{-7}$ & 47/66/9 \\
Score $\geq 5$ (pp) & 17.21 & [6.00, 28.43] & 3.04 & 121 & 0.003 & 0.006 & 36/71/15 \\
Pre-test score (points) & 0.25 & [-0.12, 0.61] & 1.35 & 121 & 0.180 & --- & 60/9/53 \\
% End tables/physics-effects.tex
\bottomrule
\end{tabular*}
\tabnote{The 122 learners with both lessons enter each comparison. Cutoff differences are in percentage points (pp). Counts identify learners with better AI scores, ties, or better classroom scores, or the corresponding outcomes for a binary cutoff. Intervals are pointwise. Two-sided paired \(t\) tests use learner-level differences. Holm adjustment covers the four exploratory outcome tests, excluding the pre-test diagnostic. Public fields do not support adjustment for peer-group assignment or period.}
\end{table}
% End tables/blocks-physics.tex
\FloatBarrier

\subsection{Mathematics advantages were larger during assisted practice}

The non-honors archive contained 2,899 sessions contributed by 839 pupils across 44 classrooms. The adjusted models used 2,848 sessions from 825 pupils in the same 44 classrooms. Fifty records lacked prior GPA and one additional record lacked a grader code. The mean practice score in the control arm was 28.4\% (SD 28.7) and the mean unaided score was 32.1\% (SD 27.7). Table~\ref{tab:math-summary} provides the denominators and raw score distributions by arm.

Relative to control, the adjusted practice advantage was \PracticeBase\ percentage points with GPT Base and \PracticeTutor\ with GPT Tutor. Comparing the two tools directly, the guarded tool raised practice scores by 22.43 percentage points (95\% CI 15.53 to 29.32). All three practice contrasts retained small Holm-adjusted \(P\) values (Table~\ref{tab:math-effects}). The refitted control contrasts reproduce the publisher's coefficients and clustered standard errors to the precision shown in the original Table 1.

On the unaided exam, the GPT Base contrast with control was \ExamBase\ percentage points (pointwise 95\% CI \ExamBaseLow\ to \ExamBaseHigh, Holm-adjusted \(P=0.059\)). The GPT Tutor contrast was \ExamTutor\ percentage points (95\% CI \ExamTutorLow\ to \ExamTutorHigh); the interval allows a small decrement or improvement. The direct tutor-versus-base contrast was 5.00 percentage points (95\% CI 0.30 to 9.70; Holm-adjusted \(P=0.075\)). None of the three exam comparisons passed the 0.05 threshold after adjustment for the six reported contrasts. In direct phase comparisons, the adjusted advantage was larger during practice by 19.14 percentage points for GPT Base (95\% CI 13.72 to 24.55) and 36.56 for GPT Tutor (95\% CI 31.52 to 41.60), each relative to control (Table~\ref{tab:math-phase}). These contrasts compare performance on different assessments scored on the same proportion scale.

The negative GPT Base exam coefficient persisted when deleting classrooms one at a time (\(-6.83\) to \(-3.02\) percentage points). Its interval included zero when adjustment was limited to grade and session, both on all archived non-honors records and when fitting on the same rows as the primary model. Adding the honors classrooms gave a larger negative point estimate of \(-6.39\) percentage points (95\% CI \(-11.71\) to \(-1.06\)). The practice advantage persisted across the three sensitivity specifications (Table~\ref{tab:math-robust}). The strongest common finding was higher performance during assisted practice. The magnitude and precision of exam effects depended on design and analysis choices.

% Begin tables/blocks-math.tex
\begin{table}[!htbp]
\centering\small
\caption{Analysis sample and observed scores in the high-school mathematics experiment.}
\label{tab:math-summary}
\begin{tabular*}{\linewidth}{@{\extracolsep{\fill}}lrrrrrr@{}}
\toprule
Assigned arm & Classrooms & Pupils &
\shortstack{Archived\\sessions} & \shortstack{Adjusted\\sessions} &
\shortstack{Practice score\\mean (SD)} & \shortstack{Unaided score\\mean (SD)} \\
\midrule
% Begin tables/math-description.tex
% Generated by research/statistical_analysis.py
Control & 17 & 320 & 1,076 & 1,062 & 28.4 (28.7) & 32.1 (27.7) \\
GPT Base & 13 & 242 & 838 & 824 & 47.4 (25.8) & 28.7 (23.3) \\
GPT Tutor & 14 & 277 & 985 & 962 & 66.9 (30.9) & 31.5 (28.1) \\
% End tables/math-description.tex
\bottomrule
\end{tabular*}
\tabnote{Non-honors classrooms. Pupils and raw means refer to all archived records. Adjusted sessions have nonmissing prior GPA and grader code. Scores are percentages of available points and pooled across student-sessions within arm. Data: \citet{bastani2025}.}
\end{table}

\begin{table}[!htbp]
\centering\small
\setlength{\tabcolsep}{4pt}
\caption{Adjusted differences in assisted practice and unaided examination scores.}
\label{tab:math-effects}
\begin{tabular*}{\linewidth}{@{\extracolsep{\fill}}llrrrrrrr@{}}
\toprule
Outcome & Contrast & Effect & 95\% CI & SE & $t$ & df & $P$ & Holm $P$ \\
\midrule
% Begin tables/math-effects.tex
% Generated by research/statistical_analysis.py
Assisted practice & Base minus control & 13.70 & [7.45, 19.95] & 3.10 & 4.42 & 43 & $6.55\times10^{-5}$ & $2.62\times10^{-4}$ \\
Assisted practice & Tutor minus control & 36.13 & [29.73, 42.53] & 3.17 & 11.39 & 43 & $1.45\times10^{-14}$ & $8.71\times10^{-14}$ \\
Assisted practice & Tutor minus Base & 22.43 & [15.53, 29.32] & 3.42 & 6.56 & 43 & $5.59\times10^{-8}$ & $2.79\times10^{-7}$ \\
Unaided exam & Base minus control & -5.43 & [-9.96, -0.91] & 2.24 & -2.42 & 43 & 0.020 & 0.059 \\
Unaided exam & Tutor minus control & -0.43 & [-3.13, 2.27] & 1.34 & -0.32 & 43 & 0.749 & 0.749 \\
Unaided exam & Tutor minus Base & 5.00 & [0.30, 9.70] & 2.33 & 2.15 & 43 & 0.038 & 0.075 \\
% End tables/math-effects.tex
\bottomrule
\end{tabular*}
\tabnote{Each fitted model uses 2,848 pupil-sessions (825 pupils, 44 classrooms). Effect and standard error (SE) are in percentage points. Ordinary least-squares models include prior GPA and teacher, grader, grade and session fixed effects. Inference uses class-clustered CR1 variance, pointwise 95\% confidence intervals and two-sided \(t\) tests. The last column applies Holm adjustment jointly to all six contrasts.}
\end{table}
% End tables/blocks-math.tex
\FloatBarrier

\subsection{Delayed outcomes and institutional transitions}

In a study of 405 English students aged 14--15, unaided note-taking outperformed language-model use alone on a reading assessment three days later. Combining notes with a language model improved some outcomes relative to model use alone, with no benefit for free recall \citep{kreijkes2026}. A school mathematics experiment found slower practice progression with AI and limited delayed gains concentrated on practiced material in the mastery workflow \citep{oreopoulos2026mastery}. In Nigeria, a six-week after-school program combining generative AI, extra study time and instructional support improved a composite of English, AI and digital skills by 0.31 standard deviations \citep{desimone2025}. Assignment to school practice software with an AI tutor in an 18-school Tennessee cluster experiment corresponded to about 0.06--0.08 standard deviations of mathematics achievement over a school year under the existing schedule \citep{oreopoulos2026one}. These longer-duration measurements help locate when score differences persist, while time to a confirmed common threshold remains a separate outcome.

The Early College High School lottery study found that combining high school and college could accelerate postsecondary attainment \citep{edmunds2020}. A matched study of mathematically precocious youth found that the first-publication difference between 363 grade skippers and 657 controls ranged from roughly three years for the 1972 cohort to 0.3 years for the 1980 cohort \citep{park2013}. The cohort differences and selection on motivation or opportunity limit extrapolation to wider populations. A publication date also leaves mentors' and learners' respective roles unresolved. A separate longitudinal study of similarly selected cohorts found no consistent association between academic acceleration and midlife psychological well-being \citep{bernstein2021}.

\subsection{Entry limits and exit timing can absorb readiness gains}

\begin{figure}[!htb]
\centering
\includegraphics[width=\linewidth]{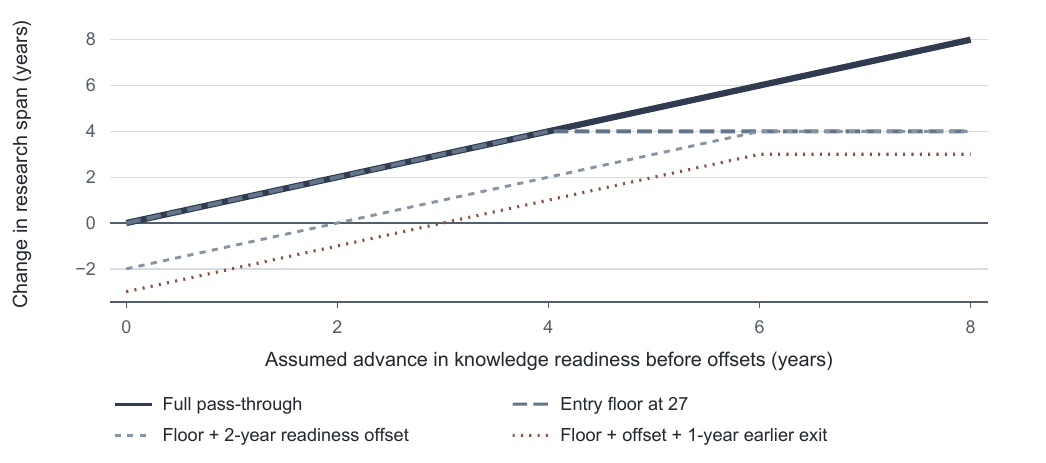}
\caption{Deterministic changes in potential research span under alternative assumptions. Curves connect nine evaluations per case. All cases share a baseline entry age of 31 and exit at 65. The constrained cases successively add an age-27 floor, a two-year readiness offset, and one-year earlier exit. Coincident lines indicate identical modeled outcomes at those inputs.}
\label{fig:scenario}
\end{figure}

In the four illustrative scenarios, a four-year readiness advance generated span gains of 4, 4, 2 and 1 years as the model successively imposed an age-27 floor, a two-year readiness offset and a one-year earlier exit (Table~\ref{tab:scenario-cases} and Fig.~\ref{fig:scenario}). Under the last case, a three-year readiness advance was needed to break even. At four years of advance, adding earlier exit halved the gain from two years to one. The combination of the floor and earlier exit capped the gain at three years once the assumed readiness advance reached six.

The 576-case grid shows the range across a larger set of gate and exit assumptions (Table~\ref{tab:scenario-grid}). At a four-year advance, modeled changes ranged from \(-1\) to \(+5\) years. Of the 64 settings at this advance, \ScenarioPositive\ produced gains, \ScenarioZero\ were unchanged and \ScenarioNegative\ produced losses. Losses disappeared at five or more years of assumed advance within this grid. Four cases still had zero gain at eight years, all with a floor at 29 and exit two years earlier. The two-year budget for earlier entry in those cases was exactly absorbed by exit. The case counts describe the consequences of the chosen parameters and have no probabilistic interpretation.

% Begin tables/blocks-scenarios.tex
\begin{table}[!htbp]
\centering\small
\caption{Changes in potential research span in four illustrative scenarios.}
\label{tab:scenario-cases}
\begin{tabular*}{\linewidth}{@{\extracolsep{\fill}}rrrrr@{}}
\toprule
\shortstack{Readiness\\advance} & \shortstack{Full\\pass-through} &
\shortstack{Entry floor\\at age 27} & \shortstack{Floor + 2-yr\\readiness offset} &
\shortstack{Floor + offset +\\1-yr earlier exit} \\
\midrule
% Begin tables/scenario-cases.tex
% Generated by research/statistical_analysis.py
0 & 0 & 0 & -2 & -3 \\
1 & 1 & 1 & -1 & -2 \\
2 & 2 & 2 & 0 & -1 \\
3 & 3 & 3 & 1 & 0 \\
4 & 4 & 4 & 2 & 1 \\
5 & 5 & 4 & 3 & 2 \\
6 & 6 & 4 & 4 & 3 \\
7 & 7 & 4 & 4 & 3 \\
8 & 8 & 4 & 4 & 3 \\
% End tables/scenario-cases.tex
\bottomrule
\end{tabular*}
\tabnote{All values are years. Cells show the difference from the baseline span of 34 years. A negative cell means a shorter span. Readiness advance is specified before applying any offset.}
\end{table}
% End tables/blocks-scenarios.tex

\FloatBarrier
\section{Discussion}

The historical results narrow the trend that a theory of accumulated knowledge must explain. Doctorate completion time did not rise monotonically, and most of the long-run movement appears in the two clocks that include time before doctoral-program entry. A model in which knowledge accumulates while research groups specialize and institutions alter training can accommodate such variation. The cohort medians alone cannot identify the contributions of prerequisite growth, specialization, selection into doctoral study, funding or program redesign.

The educational evidence identifies a second constraint on the proposed pathway. A higher immediate physics post-test score persisted across baseline-adjustment models, but the paired gain estimate was smaller and less precise. In mathematics, strong assisted-practice effects did not translate into a detectable unaided advantage. These findings concern different populations and interventions, yet converge on the importance of defining the endpoint before comparing instructional speed. The current experiments cannot establish that learners spend less time reaching and retaining a common level of competence.

The sensitivity analysis shows how the institutional constraint can operate even if a study eventually establishes a durable readiness gain. The latest entry gate can cap the gain, and an earlier exit can consume it entirely. Estimating benefits for researchers therefore requires observing the dates and intensity of their work alongside educational outcomes.

\subsection{Institutional and developmental constraints}

Flexible recognition of prerequisites, access to individual courses, and early supervised placements could allow learners to use earlier readiness. Scheduled admissions, supervisor availability, funding, and laboratory capacity can delay entry even if learners meet the competency standard. An advance for one learner can displace another when placements are fixed. Population-level claims therefore require measuring how opportunity is distributed and whether total supported research time increases.

Practical proficiency, verification, collaboration, ethics, and social development also depend on supervised experience. Learners must be able to recognize fabricated sources and challenge plausible errors. Learning environments that accelerate some forms of instruction can still require substantial time for practice and mentorship \citep{chan2026,oecd2026}. Moreover, AI can change how incumbent scientists work and thereby shift the competencies required for entry \citep{cockburn2018}. Employment, interruptions, and exit can change the time ultimately devoted to research. Historical evidence on the U.S. science and engineering workforce illustrates the importance of distinguishing retirement from movement into other occupations \citep{blau2017}.

\subsection{Tests of the hypothesis}

Instructional trials could compare a source-grounded tutor with an otherwise comparable non-generative adaptive program, adding a human-tutoring arm where feasible. A common assessment schedule, blinded scoring, unseen problems and delayed confirmation would align the mastery criterion across groups. Let \(T\) be elapsed calendar time to the first qualifying assessment that is confirmed at a later unaided assessment, and let \(\tau\) be the common end of follow-up, allowing time to verify the qualifying result. The intention-to-treat contrast
\begin{equation}
\Delta_{\mathrm{mastery}}(\tau)=
\int_0^\tau\left[\Pr(T>t\mid A=0)-\Pr(T>t\mid A=1)\right]dt
\end{equation}
measures the expected reduction in time without confirmed mastery under assignment \(A=1\). Because attainment is assessed at visits, an interval-censored analysis or a discrete-time model with the common assessment schedule would reflect the observation process. Censoring assumptions should be examined under differential dropout. Calendar time, logged active time and probability of mastery by \(\tau\) describe different aspects of the intervention. This estimand is proposed for a future design.

A subsequent design could cross randomized tutor access with access to flexible research placements. A placement lottery or a credible policy change could identify the institutional link where direct assignment is infeasible. Measuring eligibility, placement, and first verified contribution separately would reveal whether any earlier attainment changes realized research entry. Evaluations should distinguish the effect of assignment from comparisons conditioned on post-treatment attainment. A stable benchmark would permit comparison across cohorts, while an updated benchmark could reflect changing research practices.

Longitudinal follow-up could then link education, placements, contributions, and employment with participant consent. Common age windows would support comparisons of accumulated active research time, including interruptions and re-entry. Evaluations should also measure effects on access, safeguarding, and the quality of contributions. These outcomes would distinguish the effects of faster instruction from the effects of giving learners more opportunity to do research.

\section{Conclusion}

The memory-implant analogy highlights a practical question raised by the burden of knowledge: how quickly can a learner put an unfamiliar method to use? External AI tools can make explanations, procedures, and feedback available during work. If those supports help learners reach a durable standard sooner, some of the time currently spent acquiring prerequisites could become available for supervised scientific work. The educational gain would have to transfer to new problems and persist on independent assessment.

The reanalyses show why this distinction matters. In undergraduate physics, the immediate post-test difference among 122 complete pairs was \PhysicsEffect\ points on a six-point scale (95\% CI \PhysicsLow\ to \PhysicsHigh). The pre-to-post gain difference was smaller, at 0.40 points, with an interval spanning zero. In high-school mathematics, standard and guarded GPT access increased assisted practice scores by \PracticeBase\ and \PracticeTutor\ percentage points, respectively. Neither arm showed a clear advantage on the unaided exam. Across U.S. fields, median time from bachelor's degree to doctorate rose from 8.7 years in 1975 to 10.9 in 1995 and fell to 8.6 in 2025.

Any gain in research time would also depend on when learners can enter research and how long they remain active. In the illustrative model, a four-year advance in knowledge readiness yielded four additional calendar years for research when access and exit permitted it. With an entry floor, a readiness offset, and earlier exit, the same assumed advance yielded one additional year. Testing whether external AI support can ultimately speed scientific work requires measuring time to delayed independent mastery, time to a first verified research contribution, and the rate of verified contributions per unit of active research time.

\section*{Data and code availability}

The Survey of Earned Doctorates workbooks are available from the National Center for Science and Engineering Statistics. The 2024 release provides data on \href{https://www.ncses.nsf.gov/pubs/nsf25349/assets/data-tables/tables/nsf25349-tab001-012.xlsx}{time to doctorate} and \href{https://www.ncses.nsf.gov/pubs/nsf25349/assets/data-tables/tables/nsf25349-tab003-007.xlsx}{age at doctorate} \citep{sed2024}. The 2025 release provides the corresponding workbooks for \href{https://www.ncses.nsf.gov/pubs/nsf26326/assets/data-tables/tables/nsf26326-tab001-012.xlsx}{time to doctorate} and \href{https://www.ncses.nsf.gov/pubs/nsf26326/assets/data-tables/tables/nsf26326-tab003-007.xlsx}{age at doctorate} \citep{sed2025}. The original study authors provide the \href{https://codeload.github.com/HarvardAItutor/Study-Data-v4/zip/c5bf864c5369fbedd61c248743a89da95dcaa114}{physics lesson records (ZIP)} \citep{kestin2025} and the \href{https://raw.githubusercontent.com/obastani/GenAICanHarmLearning/2f63dae1a01d51453826fe07ef5cf6678e339588/main_regressions/final_data.csv}{mathematics session records (CSV)} \citep{bastani2025}. The Python analysis scripts and Skia figure-generation code are forthcoming, and inquiries may be directed to the corresponding author.

\FloatBarrier
\appendix
\renewcommand{\thetable}{A\arabic{table}}
\setcounter{table}{0}
% Begin tables/blocks-appendix.tex
\begin{appendixtable}
\section{Supplementary results}
\subsection{Doctorate cohorts by field}
\centering\footnotesize
\caption{Latest cohort medians and decade changes by field, timing origin and release.}
\label{tab:sed-fields}
\begin{tabularx}{\linewidth}{@{}Yrrrrrr@{}}
\toprule
 & \multicolumn{3}{c}{2024 release} & \multicolumn{3}{c}{2025 release} \\
\cmidrule(lr){2-4}\cmidrule(l){5-7}
Field & Bachelor's & Graduate & Doctoral & Bachelor's & Graduate & Doctoral \\
\midrule
% Begin tables/sed-field-detail.tex
% Generated by research/statistical_analysis.py
All fields & 8.6 (-0.2) & 7.3 (0.0) & 5.7 (0.0) & 8.6 (-0.1) & 7.0 (-0.3) & 5.8 (0.1) \\
S\&E & 8.0 (0.0) & 6.8 (0.0) & 5.6 (-0.1) & 8.0 (0.0) & 6.8 (0.0) & 5.7 (0.0) \\
Agriculture and natural resources & 8.6 (-0.7) & 7.3 (-0.3) & 5.0 (-0.2) & 8.6 (-0.5) & 7.0 (-0.3) & 5.0 (-0.2) \\
Biological and biomedical sciences & 7.9 (0.2) & 6.4 (-0.1) & 5.7 (0.0) & 8.0 (0.3) & 6.3 (-0.2) & 5.7 (0.0) \\
Computer and information sciences & 8.2 (-0.3) & 7.0 (-0.4) & 5.6 (-0.1) & 8.1 (-0.5) & 7.0 (-0.6) & 5.6 (-0.3) \\
Engineering & 7.4 (0.1) & 6.5 (0.0) & 5.3 (0.1) & 7.4 (0.1) & 6.4 (-0.3) & 5.3 (0.1) \\
Geosciences, atmosphere and oceans & 8.0 (-0.5) & 6.8 (-0.5) & 5.6 (-0.1) & 7.8 (-0.2) & 6.4 (-0.6) & 5.7 (0.1) \\
Health sciences & 11.0 (-1.0) & 8.8 (-0.5) & 5.0 (-0.3) & 11.0 (-0.7) & 8.7 (-0.6) & 5.0 (-0.3) \\
Mathematics and statistics & 7.0 (0.0) & 6.1 (-0.2) & 5.3 (0.0) & 7.0 (0.1) & 6.1 (0.1) & 5.6 (0.3) \\
Physical sciences & 6.7 (-0.1) & 6.0 (-0.1) & 5.7 (0.0) & 6.8 (0.1) & 6.0 (0.0) & 5.8 (0.1) \\
Psychology & 8.7 (0.4) & 6.9 (-0.1) & 5.8 (-0.2) & 8.9 (0.6) & 7.0 (0.0) & 5.8 (-0.2) \\
Social sciences & 10.3 (0.0) & 8.8 (0.1) & 6.0 (-0.2) & 10.3 (0.1) & 8.8 (0.5) & 6.0 (0.0) \\
Non-S\&E & 12.6 (0.4) & 10.1 (0.2) & 5.9 (-0.4) & 12.7 (0.5) & 10.0 (0.1) & 5.9 (-0.4) \\
Business & 10.2 (-0.7) & 8.7 (0.0) & 5.0 (0.0) & 10.8 (0.1) & 8.8 (0.1) & 5.3 (0.3) \\
Education & 15.6 (0.8) & 12.3 (0.6) & 5.5 (-0.4) & 15.5 (0.7) & 12.0 (0.3) & 5.4 (-0.6) \\
Humanities and arts & 11.3 (0.3) & 9.7 (0.4) & 6.8 (-0.2) & 11.3 (0.3) & 9.5 (0.3) & 6.8 (-0.2) \\
Other non-science and engineering & 12.0 (0.2) & 9.8 (0.1) & 5.7 (0.0) & 12.0 (0.3) & 9.8 (0.5) & 5.3 (-0.4) \\
% End tables/sed-field-detail.tex
\bottomrule
\end{tabularx}
\tabnote{Cells give latest median (change from ten years earlier), in years. An em dash marks an unavailable decade comparison. The archived CSV records source-cell addresses and all reported cohorts. These field labels are those in the SED harmonized trend classification \citep{sed2024,sed2025}.}
\end{appendixtable}

\begin{appendixtable}
\centering\footnotesize
\setlength{\tabcolsep}{4pt}
\caption{Age at doctorate award by field and release.}
\label{tab:sed-ages}
\begin{tabularx}{\linewidth}{@{}Yrrrrrrrrrr@{}}
\toprule
 & \multicolumn{2}{c}{Reporting birth year} & \multicolumn{2}{c}{Median age} &
 \multicolumn{6}{c}{2025 share by age group (\%)} \\
\cmidrule(lr){2-3}\cmidrule(lr){4-5}\cmidrule(l){6-11}
Field & 2024 & 2025 & 2024 & 2025 & $\leq 25$ & 26--30 & 31--35 & 36--40 & 41--45 & $>45$ \\
\midrule
% Begin tables/sed-ages.tex
% Generated by research/statistical_analysis.py
All fields & 54,344 & 54,277 & 31.4 & 31.4 & 0.8 & 45.4 & 30.4 & 11.2 & 5.3 & 6.8 \\
S\&E & 43,530 & 43,640 & 30.7 & 30.7 & 0.9 & 52.2 & 30.1 & 9.2 & 3.6 & 4.0 \\
Agriculture and natural resources & 1,242 & 1,238 & 31.8 & 31.7 & 1.1 & 42.6 & 31.7 & 14.8 & 5.5 & 4.3 \\
Biological and biomedical sciences & 9,327 & 9,402 & 30.4 & 30.4 & 0.6 & 56.3 & 32.1 & 7.3 & 2.2 & 1.6 \\
Computer and information sciences & 2,383 & 2,660 & 30.8 & 30.6 & 1.6 & 52.2 & 29.6 & 8.6 & 3.7 & 4.3 \\
Engineering & 9,859 & 9,994 & 30.1 & 30.1 & 1.2 & 58.9 & 29.1 & 6.7 & 2.1 & 2.0 \\
Geosciences, atmosphere and oceans & 1,144 & 1,125 & 30.7 & 30.4 & 0.9 & 55.6 & 29.1 & 8.7 & 3.3 & 2.5 \\
Health sciences & 2,630 & 2,625 & 34.4 & 34.8 & 0.5 & 27.4 & 27.2 & 17.5 & 10.4 & 17.1 \\
Mathematics and statistics & 1,878 & 1,911 & 29.3 & 29.6 & 2.2 & 64.2 & 24.9 & 5.5 & 2.0 & 1.2 \\
Interdisciplinary sciences & 1,507 & 1,628 & 31.3 & 31.2 & 1.0 & 47.1 & 28.8 & 12.2 & 4.9 & 6.0 \\
Physical sciences & 5,124 & 5,013 & 29.3 & 29.2 & 1.0 & 70.4 & 22.0 & 4.4 & 1.2 & 0.9 \\
Psychology & 3,614 & 3,506 & 31.3 & 31.4 & 0.6 & 45.3 & 32.0 & 10.7 & 4.8 & 6.6 \\
Social sciences & 4,822 & 4,538 & 33.2 & 33.3 & 0.2 & 27.5 & 40.4 & 17.3 & 6.9 & 7.6 \\
Non-S\&E & 10,814 & 10,637 & 36.0 & 36.1 & 0.3 & 17.3 & 31.7 & 19.7 & 12.4 & 18.6 \\
Business & 1,236 & 1,158 & 33.8 & 34.3 & D & 24.6 & 35.6 & 15.5 & D & 16.1 \\
Education & 3,670 & 3,709 & 39.7 & 39.8 & 0.2 & 9.7 & 23.5 & 20.8 & 17.7 & 28.0 \\
Humanities & 3,066 & 3,054 & 34.6 & 34.6 & D & 20.5 & 38.4 & 19.5 & D & 11.4 \\
Visual and performing arts & 795 & 726 & 34.3 & 34.4 & D & 23.1 & 36.5 & 21.9 & D & 9.0 \\
Other non-science and engineering & 2,047 & 1,990 & 35.3 & 35.4 & 0.6 & 20.1 & 32.9 & 19.5 & 10.2 & 16.7 \\
% End tables/sed-ages.tex
\bottomrule
\end{tabularx}
\tabnote{Percentages are rounded as published. D denotes a suppressed cell. Field groups and age denominators follow SED Table 3--7 \citep{sed2024,sed2025}.}
\end{appendixtable}

\subsection{Robustness of lesson and examination results}

\begin{appendixtable}
\centering\small
\caption{Alternative estimates for the undergraduate physics post-test difference.}
\label{tab:physics-robust}
\begin{tabularx}{\linewidth}{@{}Yrrrrrrr@{}}
\toprule
Model & Learners & Lessons & Effect & 95\% CI & $t$ & df & $P$ \\
\midrule
% Begin tables/physics-sensitivity.tex
% Generated by research/statistical_analysis.py
Paired post-test, adjusted for pre-test difference & 122 & 244 & 0.62 & [0.36, 0.87] & 4.80 & 120 & $4.62\times10^{-6}$ \\
All records, learner-clustered & 194 & 316 & 0.74 & [0.51, 0.98] & 6.15 & 193 & $4.34\times10^{-9}$ \\
All records, learner-clustered, pre-test adjusted & 194 & 316 & 0.70 & [0.46, 0.94] & 5.84 & 193 & $2.20\times10^{-8}$ \\
% End tables/physics-sensitivity.tex
\bottomrule
\end{tabularx}
\tabnote{Effects are on the six-point post-test scale. The paired estimate is the intercept of the post-test difference regressed on the pre-test difference, with HC3 variance. Available-record models use learner-clustered CR1 variance. Intervals are pointwise and \(P\) values are two-sided and unadjusted.}
\end{appendixtable}

\begin{appendixtable}
\centering\small
\caption{Sign-based checks for the paired physics analysis.}
\label{tab:physics-signs}
\begin{tabular*}{\linewidth}{@{\extracolsep{\fill}}lrrrrr@{}}
\toprule
Outcome & $d_z$ & AI higher & Tie & Class higher & Sign-test $P$ \\
\midrule
% Begin tables/physics-signs.tex
% Generated by research/statistical_analysis.py
Post-test score (points) & 0.45 & 78 & 10 & 34 & $3.91\times10^{-5}$ \\
Pre-to-post gain (points) & 0.18 & 63 & 6 & 53 & 0.403 \\
Score $\geq 4$ (pp) & --- & 47 & 66 & 9 & $2.57\times10^{-7}$ \\
Score $\geq 5$ (pp) & --- & 36 & 71 & 15 & 0.005 \\
Pre-test score (points) & 0.12 & 60 & 9 & 53 & 0.573 \\
% End tables/physics-signs.tex
\bottomrule
\end{tabular*}
\tabnote{Effects use the 122 complete pairs. $d_z$ divides the mean paired score difference by its standard deviation and is shown for score outcomes. The sign tests compare the proportion of positive differences to one half among nontied pairs, with two-sided, unadjusted probabilities.}
\end{appendixtable}

\begin{appendixtable}
\centering\small
\setlength{\tabcolsep}{4pt}
\caption{Sensitivity of high-school mathematics effects to adjustment and classroom composition.}
\label{tab:math-robust}
\begin{tabular*}{\linewidth}{@{\extracolsep{\fill}}llrrrr@{}}
\toprule
 & & \multicolumn{2}{c}{Grade and session only} & \multicolumn{2}{c}{Full adjustment} \\
\cmidrule(lr){3-4}\cmidrule(l){5-6}
Outcome & Contrast & All non-honors & Matched sample & With honors & Omit one class \\
\midrule
% Begin tables/math-sensitivity.tex
% Generated by research/statistical_analysis.py
Assisted practice & Base minus control & 19.1 [11.2, 27.0] & 19.1 [11.2, 27.0] & 10.1 [3.8, 16.5] & [11.9, 16.4] \\
Assisted practice & Tutor minus control & 37.7 [29.9, 45.4] & 37.7 [29.9, 45.4] & 35.9 [29.5, 42.3] & [34.1, 39.2] \\
Assisted practice & Tutor minus Base & 18.6 [10.4, 26.7] & 18.6 [10.4, 26.7] & 25.8 [18.8, 32.7] & [19.0, 24.7] \\
Unaided exam & Base minus control & -3.4 [-10.3, 3.5] & -3.4 [-10.4, 3.6] & -6.4 [-11.7, -1.1] & [-6.8, -3.0] \\
Unaided exam & Tutor minus control & -1.3 [-7.9, 5.2] & -1.3 [-7.9, 5.4] & 0.1 [-3.5, 3.7] & [-1.1, 0.4] \\
Unaided exam & Tutor minus Base & 2.0 [-5.3, 9.4] & 2.2 [-5.3, 9.6] & 6.5 [1.4, 11.6] & [2.9, 6.4] \\
% End tables/math-sensitivity.tex
\bottomrule
\end{tabular*}
\tabnote{Effects are percentage points (pointwise 95\% CI in brackets). Matched sample uses the 2,848 complete sessions from the main model. All non-honors uses 2,899 sessions. With honors uses 3,200 complete sessions from 50 classrooms. The final column reports the minimum and maximum point estimates in 44 one-class deletions.}
\end{appendixtable}
\begin{appendixtable}
\centering\small
\caption{Direct comparisons of treatment effects between assisted and unaided phases.}
\label{tab:math-phase}
\begin{tabular*}{\linewidth}{@{\extracolsep{\fill}}lrrrrrrr@{}}
\toprule
Contrast & Difference & 95\% CI & SE & $t$ & df & $P$ & Holm $P$ \\
\midrule
% Begin tables/math-phase.tex
% Generated by research/statistical_analysis.py
Base minus control & 19.14 & [13.72, 24.55] & 2.69 & 7.12 & 43 & $8.51\times10^{-9}$ & $1.70\times10^{-8}$ \\
Tutor minus control & 36.56 & [31.52, 41.60] & 2.50 & 14.62 & 43 & $2.71\times10^{-18}$ & $8.13\times10^{-18}$ \\
Tutor minus Base & 17.42 & [11.94, 22.91] & 2.72 & 6.40 & 43 & $9.44\times10^{-8}$ & $9.44\times10^{-8}$ \\
% End tables/math-phase.tex
\bottomrule
\end{tabular*}
\tabnote{Each contrast compares the adjusted practice effect with the adjusted exam effect, on the percentage-point scale. Both scores enter as a difference within each of 2,848 pupil-sessions. Standard errors are clustered across 44 classrooms, and Holm adjustment covers the three phase contrasts.}
\end{appendixtable}

\begin{appendixtable}
\subsection{Model sensitivity across entry and exit conditions}
\centering\small
\caption{Research-span changes across 576 hypothetical parameter combinations.}
\label{tab:scenario-grid}
\begin{tabular*}{\linewidth}{@{\extracolsep{\fill}}rrrrrrr@{}}
\toprule
\shortstack{Readiness\\advance} & Settings & \shortstack{Minimum\\change} & \shortstack{Maximum\\change} &
\shortstack{Negative\\change} & \shortstack{Zero\\change} & \shortstack{Positive\\change} \\
\midrule
% Begin tables/scenario-sensitivity.tex
% Generated by research/statistical_analysis.py
0 & 64 & -5 & 1 & 52 & 8 & 4 \\
1 & 64 & -4 & 2 & 40 & 12 & 12 \\
2 & 64 & -3 & 3 & 24 & 16 & 24 \\
3 & 64 & -2 & 4 & 12 & 13 & 39 \\
4 & 64 & -1 & 5 & 4 & 10 & 50 \\
5 & 64 & 0 & 6 & 0 & 7 & 57 \\
6 & 64 & 0 & 7 & 0 & 4 & 60 \\
7 & 64 & 0 & 8 & 0 & 4 & 60 \\
8 & 64 & 0 & 9 & 0 & 4 & 60 \\
% End tables/scenario-sensitivity.tex
\bottomrule
\end{tabular*}
\tabnote{Readiness advances and extrema are in years. Negative, zero and positive columns are counts over the 64 entry-floor, offset and exit combinations evaluated at each readiness advance.}
\end{appendixtable}
% End tables/blocks-appendix.tex
\bibliographystyle{plainnat}
\bibliography{references}

\end{document}